\documentclass[10pt,journal,compsoc]{IEEEtran}
\usepackage[T1]{fontenc}
\usepackage{amsmath,amsfonts}
\usepackage{algorithmic}
\usepackage{algorithm}
\usepackage{array}
\usepackage[caption=false,font=footnotesize,labelfont=sf,textfont=sf]{subfig}
\usepackage{textcomp}
\usepackage{stfloats}
\usepackage{url}
\usepackage{verbatim}
\usepackage{graphicx}
\usepackage[table]{xcolor}
\definecolor{RED}{rgb}{1,0,0}
\usepackage[nocompress]{cite}
\usepackage{booktabs}
\usepackage[hidelinks]{hyperref}
\hypersetup{pdftitle={Moonward: Toward a Versatile Foundation Model for Understanding the Moon's Surface},
            pdfauthor={Fang Xu, Ao Sun, Zhiang Xu, Huijin Fu, Ming Wang, Gui-Song Xia}}
\newcommand{\NAME}{Moonward}
\newcommand{\eg}{\textit{e.g.}}
\newcommand{\ie}{\textit{i.e.}}

\begin{document}
\raggedbottom

\title{Moonward: Toward a Versatile Foundation Model for Understanding the Moon's Surface}

\author{Fang Xu$^\dagger$, Ao Sun$^\dagger$, Zhiang Xu, Huijin Fu, Ming Wang, and Gui-Song Xia$^*$%
\IEEEcompsocitemizethanks{%
\IEEEcompsocthanksitem Fang Xu, Ao Sun, Zhiang Xu, Huijin Fu, Ming Wang, and Gui-Song Xia are with the School of Artificial Intelligence, Wuhan University, Wuhan, 430072, China (email: xufang@whu.edu.cn, aosun02@whu.edu.cn, zhiangxu@whu.edu.cn, fuhuijin@whu.edu.cn, mingwang@whu.edu.cn, guisong.xia@whu.edu.cn).
\IEEEcompsocthanksitem $^\dagger$ These authors contribute equally.
\IEEEcompsocthanksitem $^*$ Corresponding author.}%
}

\pagestyle{empty}

\IEEEtitleabstractindextext{%
\begin{abstract}
\rightskip=0pt\relax
Understanding the Moon’s surface from remote sensing data is crucial for the rapidly evolving field of lunar exploration. 
In this work, we move toward a versatile foundation model for lunar remote sensing data analysis.
The lunar surface is characterized by homogeneous textures with sparsely distributed geological structures. Meanwhile, these structures (particularly impact craters), whose actual sizes span multiple orders of magnitude, can appear morphologically similar across multi-resolution remote sensing data, posing challenges for learning geologically informative representations.
To this end, we strengthen the bridge between multi-source remote sensing data and diverse lunar interpretation tasks with three key components:
(1) \textit{\NAME-Pretrain}, a large-scale lunar remote sensing pretraining dataset. It comprises approximately 3.29 million samples curated from optical imagery, topographic elevation data, and radar backscatter measurements, spanning sub-meter to hundred-meter resolutions. 
(2) \textit{\NAME-FM}, a versatile foundation model capable of yielding representations that better characterize lunar landforms. It explicitly incorporates spatial resolution as metadata to condition visual encoding, and is pretrained with a geology-aware masking strategy. This strategy leverages sparse geological structures as both contextual cues and reconstruction targets to mitigate reconstruction bias toward homogeneous textures.
(3) \textit{\NAME-Bench}, a comprehensive benchmark comprising 12 downstream datasets. It supports standardized evaluation of lunar foundation models across diverse sensors, spatial scales, prediction granularities, and interpretation objectives.
Experimental comparisons against representative terrestrial and planetary foundation models demonstrate that \NAME-FM achieves strong performance across diverse downstream tasks, providing versatile representations to support a broad range of lunar scientific and engineering applications. 
\end{abstract}

\begin{IEEEkeywords}
Remote sensing, Remote sensing image interpretation, Remote sensing foundation model
\end{IEEEkeywords}}

\maketitle
\thispagestyle{empty}

\IEEEraisesectionheading{\section{Introduction}}
\IEEEPARstart{A}{} comprehensive understanding of the Moon's surface forms the essential foundation for lunar science and exploration, powering critical applications such as geological mapping, landing-site selection, surface navigation, and resource prospecting~\cite{prasad2026moonstone, lee2026lnem}.
Given the challenges and limited spatial coverage of in situ surveys, orbital remote sensing has become the dominant means of characterizing the lunar surface at large scales~\cite{moseley2021extreme, bickel2020rockfalls}.
Lunar exploration missions worldwide, including the Lunar Reconnaissance Orbiter (LRO), the Chang'e missions, and the Chandrayaan programme, have amassed a vast archive of complementary lunar observations (\eg{}, measurements of optical and radar signals) at varying spatial resolutions~\cite{lin2024return}.
It has become imperative to extract reliable information about the lunar surface from this continually expanding archive.

Extensive studies have been devoted to lunar remote sensing data interpretation, while largely focusing on specific data sources, spatial scales, and individual tasks~\cite{yang2020lunar, carrer2024radar, sinha2024automated}.
On the one hand, lunar geological analysis requires substantial domain expertise, and the resulting scarcity of high-quality manual annotations severely constrains model generalization~\cite{ding2022object, chen2024semisupervised}.
On the other hand, task-specific models trained on data from a narrow range of domains exhibit limited transferability~\cite{11316817, ramirez2023learning}, making it difficult to meet the increasingly diverse demands of complex lunar environments and exploration
applications.
Therefore, exploring foundation models for lunar remote sensing data, drawing on the strengths of large-scale self-supervised pretraining in learning transferable representations~\cite{10949864, 11444776,10655854,yang2026mars}, paves the way for unlocking the potential of the rapidly growing archive of unlabeled lunar data to advance lunar science and exploration.

However, several key issues are required to be carefully considered in developing lunar foundation models:
\begin{itemize}
    \item Lunar remote sensing data involves heterogeneous observations with spatial resolutions ranging from sub-meter to hundreds of meters, coupled with intrinsic scale variations in lunar landforms (particularly impact craters, whose diameters span multiple orders of magnitude)~\cite{LUC-GRAS200}.
    Consequently, landforms of different actual sizes may appear morphologically similar, introducing scale ambiguity into representation learning.
    \item The lunar surface features extensive homogeneous textures, with geological structures sparsely distributed~\cite{grethen2025stereolunar}. Random masking, a mainstream strategy for self-supervised learning, is built upon the heavy spatial redundancy of images where missing patches can be recovered from neighboring ones~\cite{he2022masked}. When applied to lunar observations, it encounters a fundamental dilemma. A high masking ratio risks entirely obscuring critical geological structures, leaving insufficient visible context for meaningful reconstruction, whereas a low mask ratio tends to predominantly cover redundant background regions. Consequently, the pretraining objective becomes biased toward reconstructing homogeneous textures rather than capturing critical geological structures, impeding the learning of geologically informative representations.
    \item The practical utility of a lunar foundation model depends on its transferability across diverse downstream tasks. Therefore, a standardized, comprehensive benchmark should align with the practical demands of interpreting the lunar surface, \ie, covering observations across multiple resolutions and modalities, landforms at different scales, and a range of task formulations and geological targets. Existing datasets are used predominantly in isolated evaluations~\cite{Prieur2023BoulderNet, rs16091602} or cover a very limited range of settings~\cite{prasad2026moonstone, fraccaro2026multimodal}, constraining the systematic assessment of model transferability and hindering the development of versatile lunar foundation models.
\end{itemize}

\begin{figure*}[!t]
    \centering
    \includegraphics[width=\textwidth]{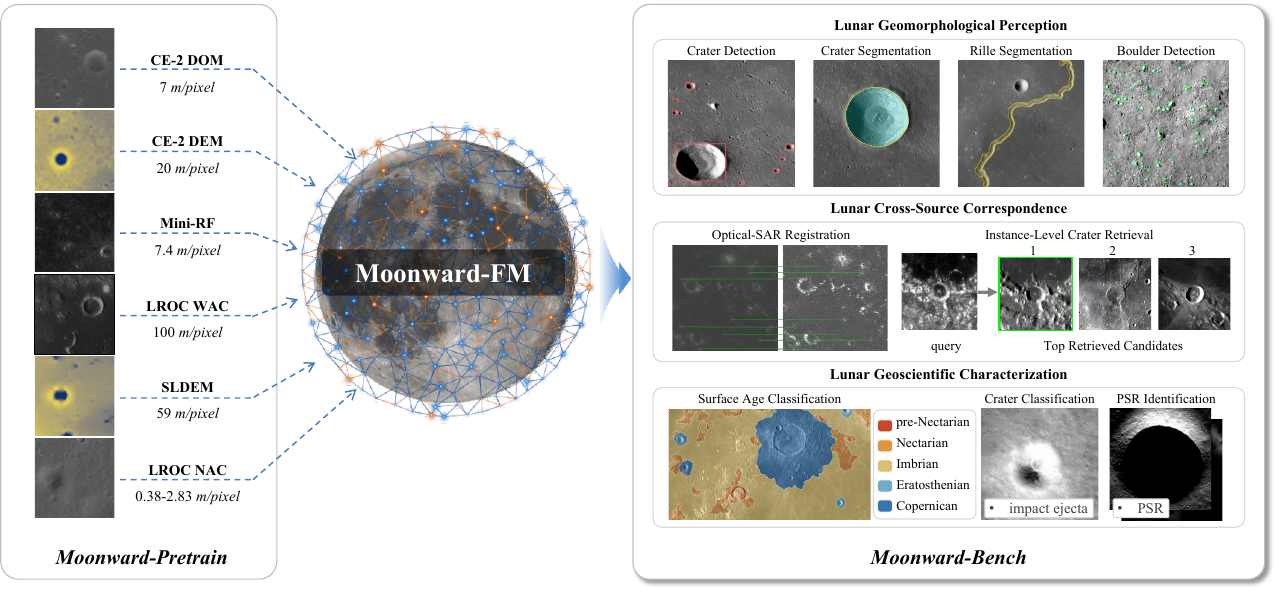}
    \caption{Overview of \NAME, from pretraining on multi-source observations spanning sub-meter to hundred-meter resolutions, to evaluation on diverse downstream tasks encompassing lunar geomorphological perception, lunar cross-source correspondence, and lunar geoscientific characterization.}
    \label{fig:lanyue_overview}
\end{figure*}

Recent efforts, including lunarFM~\cite{girona2026lunarfm}, Moonstone~\cite{prasad2026moonstone} and NASA-IBM LFM~\cite{fraccaro2026multimodal}, have contributed to the development of lunar foundation models, primarily focusing on integrating multi-source remote sensing data.
However, the Moon's distinctive geomorphic characteristics necessitate pretraining that goes beyond unifying multi-source inputs to emphasize morphological cues for reliable geomorphic representation learning.

In this paper, we introduce \NAME-FM, a lunar foundation model designed to strengthen the bridge between multi-source lunar observations and diverse lunar interpretation tasks, as illustrated in Fig.~\ref{fig:lanyue_overview}.
First, we construct \NAME-Pretrain, comprising approximately 3.29 million multi-source samples derived from CE-2 DOM, CE-2 DEM, LROC WAC, SLDEM, Mini-RF, and LROC NAC data. It spans optical reflectance, topographic elevation, and microwave backscatter across spatial scales from $0.38$ to $100$ $m$.
Observations within each multi-source sample share the same geographic footprint but are not strictly pixel-level co-registered, with each retaining its native spatial resolution.
Second, we pretrain \NAME-FM on \NAME-Pretrain with a hierarchical encoder, explicitly incorporating spatial resolution as metadata to learn scale-aware representations of lunar landforms.
To mitigate reconstruction bias arising from the texture homogeneity of the lunar surface, we introduce a geology-aware masking strategy that incorporates structural cues into random patch selection. Sparse geological structures serve as both visible context and masked reconstruction targets, encouraging \NAME-FM to learn more geologically informative representations.
Finally, we establish \NAME-Bench, a comprehensive benchmark for evaluating the transferability of lunar foundation models across 12 downstream datasets, encompassing lunar geomorphological perception (\eg{}, crater detection), lunar cross-source correspondence (\eg{}, optical-SAR registration), and lunar geoscientific characterization (\eg{}, crater-age classification).
Extensive evaluations on \NAME-Bench validate the broad applicability of \NAME-FM across diverse sensors, spatial scales, prediction granularities, and lunar interpretation objectives.
Codes, pretrained weights, and the benchmark are available on \href{https://github.com/LLuKaoo/Moonward}{\textcolor[HTML]{FF1493}{GitHub}}.

Our main contributions are summarized as follows:
\begin{itemize}
\item  We propose \NAME-FM, a lunar foundation model pretrained on the large-scale dataset \NAME-Pretrain with multi-source observations spanning sub-meter to hundred-meter scales, providing versatile and generalized representations to support a broad spectrum of lunar scientific research and engineering tasks.
\item We introduce a geology-aware masking strategy tailored to the lunar surface with homogeneous textures, where sparse geological structures serve as both contextual cues and reconstruction targets, thereby promoting the learning of geologically informative features.
\item We establish \NAME-Bench, a comprehensive benchmark comprising 12 downstream datasets across lunar geomorphological perception, lunar cross-source correspondence, and lunar geoscientific characterization, supporting standardized evaluation of lunar foundation models across diverse sensors, spatial scales, prediction granularities, and interpretation objectives.
\end{itemize}

\section{Related Work}
Large-scale self-supervised pretraining has enabled the learning of generalized, task-agnostic representations from vast archives of unlabeled remote sensing data for diverse interpretation tasks~\cite{bi2026ringmoe, feng2026tessera, li2026seamo, jakubik2025terramind, zhang2025skysensev2, zheng2025changen2}. 
In this section, we first review existing foundation models for Earth observation, which constitute the fundamental paradigm upon which most recent advances in remote sensing foundation models are built, and then discuss recent progress in representation learning for lunar observation.
\subsection{Foundation Models for Earth Observation}
Foundation models for Earth observation have received widespread attention in recent years and have achieved strong generalization across diverse downstream tasks by learning transferable representations from large-scale unlabeled remote sensing data~\cite{9844015,10655854,10949864,11316817,yang2026mars}.
Early studies primarily adapt masked image modeling to the spatial, spectral, and temporal characteristics of satellite imagery.
For instance, SatMAE incorporates temporal and spectral positional embeddings to learn representations from multispectral and multitemporal observations~\cite{NEURIPS2022_01c561df}, while Scale-MAE explicitly models ground sampling distance to support representation learning across spatial scales~\cite{reed2023scale}. CROMA combines masked reconstruction with contrastive alignment between spatially registered optical and SAR observations~\cite{NEURIPS2023_11822e84}.
Subsequent studies further extend remote sensing foundation models toward a broader range of modalities.
SkySense learns multimodal representations from optical and SAR time series~\cite{10655854}, whereas DOFA dynamically adapts its embedding parameters to different spectral configurations~\cite{xiong2024neural}. Copernicus-FM further supports both spectral and non-spectral sensors within a unified framework~\cite{11444776}. 

While these models offer increasing flexibility, they are pretrained predominantly on terrestrial observations and therefore encode Earth-specific patterns, including those associated with land cover, atmospheric effects, and seasonal dynamics. Directly transferring these models to lunar observations leads to poor feature adaptation and restricts generalization performance.
Besides, unlike terrestrial scenes rich in distinct semantic boundaries, such as infrastructure, roads, and water bodies, the lunar surface is extensively covered by ubiquitous regolith and is thus dominated by homogeneous textures with sparsely distributed geological structures.
Consequently, simply adopting pretraining mechanisms from Earth observation remains ineffective even when retrained on lunar data, as conventional objectives focus on dominant homogeneous textures while leaving sparse yet geologically critical structures under-supervised, thereby yielding representations with limited capacity to characterize lunar landforms. 
Therefore, developing representation learning methods tailored to lunar remote sensing observations is critical.

\subsection{Representation Learning for Lunar Observation}
Multimodal representation learning for lunar remote sensing observations remains relatively underexplored. Sander et al.~\cite{SANDER2026363} employ a unified Transformer to learn shared representations across high-resolution LROC NAC grayscale imagery and the corresponding elevation, surface-normal, and albedo products, exploring the potential of multimodal learning for high-resolution lunar 3D reconstruction and albedo estimation. However, it focuses primarily on closely related, spatially aligned products derived from the same imagery, with training and evaluation centered on specific cross-modal reconstruction objectives. The transferability of the learned representations to broader lunar remote sensing tasks therefore remains to be systematically investigated.

More recently, researchers have begun to develop foundation models specifically for lunar remote sensing data. 
To unify heterogeneous lunar remote-sensing observations, LunarFM~\cite{girona2026lunarfm} employs a multimodal masked autoencoder to integrate optical, topographic, thermal, radar, gravitational, and albedo observations, encoding each $0.5^\circ\times0.5^\circ$ lunar region into a shared embedding. The utility of the learned representations is illustrated through applications including similarity retrieval, few-shot resource mapping, and geological-unit classification. 
Besides, Moonstone~\cite{prasad2026moonstone} constructs a 28-channel global lunar dataset at a spatial resolution of approximately $237~m/pixel$ and introduces MG-MAE, a modality-grouped masked autoencoder for learning multimodal lunar representations.
It further establishes an evaluation benchmark covering six downstream tasks, comprising geological-unit classification, surface-age classification, elemental-composition regression, cross-modal thermal-property prediction, mare segmentation, and large-crater segmentation.
These two studies demonstrate the potential of foundation models for diverse lunar interpretation tasks, while they primarily operate on hectometer- or kilometer-scale observations, limiting their ability to represent fine-scale landforms.

Concurrently, NASA--IBM LFM~\cite{fraccaro2026multimodal} incorporates meter-resolution lunar imagery into pretraining, which adapts the multimodal masked token modeling framework of TerraMind to lunar remote sensing. It explicitly incorporates acquisition geometry (\eg{}, illumination angles) as input, learns from NAC and WAC anchored tiles at two spatial scales (\ie{}, $1$ $m/pixel$ and $100$ $m/pixel$), and demonstrates its effectiveness across four downstream datasets spanning crater detection, irregular mare patch segmentation, and ice-prospectivity regression.

Despite these advances, existing lunar foundation models~\cite{girona2026lunarfm,prasad2026moonstone,fraccaro2026multimodal} largely inherit masked reconstruction paradigms from Earth observation without explicitly accounting for the highly homogeneous appearance of lunar terrain, causing geologically informative structures to be underrepresented during pretraining. 
Moreover, existing downstream evaluations are limited in spatial granularity, focusing primarily on large-scale geological units and regional surface properties~\cite{10299641,Prieur2023BoulderNet, girona2026lunarfm,prasad2026moonstone}, or cover only a narrow range of task formulations, observation modalities, and geological targets within a restricted range of spatial scales~\cite{rs16091602,Prieur2023BoulderNet,fraccaro2026multimodal}, thus leaving the transferability and generalization of lunar foundation models insufficiently characterized.

\section{Pretraining Dataset}

\begin{table}[!t]
\centering
\setlength{\tabcolsep}{3.2pt}
\renewcommand{\arraystretch}{1.25}
\caption{Statistical information of \NAME-Pretrain.}
\label{tab:LANYUE-Pretrain}
\begin{tabular*}{\columnwidth}{@{\extracolsep{\fill}}lcccc@{}}
\toprule
Source & Modality & \# of Images & Image Size & Spatial Resolution \\
\midrule
CE-2 DOM   & Optical   & 3,106,648 & $512 \times 512$ & $7$ $m$ \\
CE-2 DEM   & Elevation & 3,075,323 & $179 \times 179$ & $20$ $m$ \\
LROC WAC   & Optical   & 3,106,648 & $36 \times 36$   & $100$ $m$ \\
SLDEM      & Elevation & 2,613,808 & $61 \times 61$   & $59$ $m$ \\
Mini-RF    & SAR       & 1,932,064 & $484 \times 484$ & $7.4$ $m$ \\
LROC NAC   & Optical   & 182,220   & $512 \times 512$ & $0.38$ - $2.83$ $m$ \\
\bottomrule
\end{tabular*}
\end{table}

\begin{figure}[!t]
    \centering
    \includegraphics[width=\columnwidth]{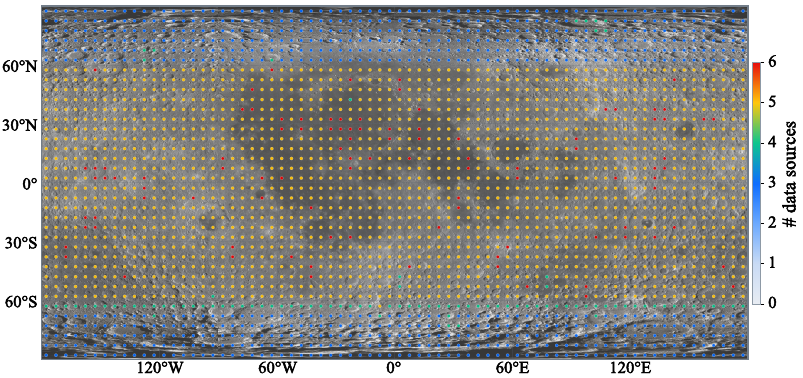}
    \caption{The global spatial distribution of \NAME-Pretrain, with each grid cell indicating the number of available observation sources.}
    \label{fig:LANYUE-Pretrain}
\end{figure}

We construct \NAME-Pretrain, a large-scale, multi-source dataset for pretraining lunar foundation models.
Its statistics are summarized in Table~\ref{tab:LANYUE-Pretrain}, and the global spatial distribution of its samples is visualized in Fig.~\ref{fig:LANYUE-Pretrain}.
The dataset integrates optical imagery, topographic elevation data, and SAR backscatter observations.
The optical component spans sub-meter, meter, and hundred-meter resolutions, drawing on LROC NAC, CE-2 DOM, and LROC WAC, respectively. 
LROC NAC imagery supports fine-scale geomorphological analysis, such as boulder detection~\cite{Prieur2023BoulderNet}. 
CE-2 DOM supports the mapping of small- to medium-scale landforms, such as subkilometer crater cataloging~\cite{LUC-GRAS200}.
LROC WAC supports regional analysis of large-scale landforms, such as geomorphic-unit delineation~\cite{KRASILNIKOV2023115422}.
Topographic elevation data are obtained from CE-2 DEM and SLDEM.
CE-2 DEM is typically paired with CE-2 DOM for topographic characterization and crater morphometry, such as measurements of crater depth and slope~\cite{LUC-GRAS200}.
SLDEM covers the lunar surface between $60^\circ\mathrm{S}$ to $60^\circ\mathrm{N}$ and supports regional topographic analysis, such as relief characterization and slope mapping~\cite{rs16091540}.
Radar backscatter data are sourced from Mini-RF, which supports surface and shallow-subsurface investigations, such as fresh crater ejecta mapping~\cite{10409221}.
Together, these complementary observations lay the foundation for transferable lunar representations across sensing modalities and spatial scales.

\subsection{Data Collection}
CE-2 DOM provides global coverage of the lunar surface at a spatial resolution of $7$ $m$.
We adopt it as the primary spatial anchor to organize large-scale multi-source remote sensing data according to its geographic footprints.
Specifically, we first partition CE-2 DOM into patches of $512\times512$ pixels on a fixed spatial grid, with each patch covering a lunar surface region of approximately $3.6$ $km$ $\times$ $3.6$ $km$. 
After patch extraction and quality filtering, approximately 3.11 million CE-2 DOM patches are retained, along with metadata specifying their geographic footprints.
For each CE-2 DOM footprint, we subsequently extract all available observations covering the same lunar region from data sources whose spatial resolutions are coarser than that of CE-2 DOM, \ie{}, CE-2 DEM, LROC WAC, SLDEM, and Mini-RF SAR. 
Rather than resampling the observations to a uniform spatial resolution, we preserve the native spatial resolution of each data source. 
Consequently, the same geographic footprint corresponds to image sizes of approximately $179\times179$, $36\times36$, $61\times61$, and $484\times484$ pixels for CE-2 DEM, LROC WAC, SLDEM, and Mini-RF SAR, respectively. 
Since the data sources differ in spatial coverage, not all of them cover every footprint. For instance, SLDEM covers only latitudes between $60^\circ\mathrm{S}$ and $60^\circ\mathrm{N}$. We therefore retain all observations available for each footprint rather than limiting the dataset to regions jointly covered by all data sources, thereby maximizing spatial coverage and sample diversity.

LROC NAC imagery has a spatial resolution of $0.38$ - $2.83$ $m$ and provides targeted, spatially discontinuous coverage of the lunar surface. 
Cropping NAC imagery to match the approximately $3.6$ $km$ $\times$ $3.6$ $km$ geographic footprint of a CE-2 DOM patch would produce substantially larger image arrays, increasing storage requirements and computational costs during pretraining.
Accordingly, we process NAC imagery independently at its native resolution and partition it into patches of $512\times512$ pixels, without requiring the resulting patches to share the same geographic footprints as the CE-2 DOM patches.
After patch extraction and filtering, approximately 182,000 NAC patches are retained, providing fine-scale lunar morphological information that complements the medium- and coarse-resolution observations.

\subsection{Dataset Characteristics}
Overall, \NAME-Pretrain comprises approximately 3.29 million pretraining samples, including approximately 3.11 million multimodal samples organized according to the geographic footprints of CE-2 DOM patches densely distributed across the lunar surface, and approximately 182,000 independently cropped high-resolution NAC samples.
Observations within each multimodal sample are not strictly pixel-level co-registered owing to factors such as differences in map projection and imaging geometry, while they share an identical geographic footprint, facilitating the learning of semantically consistent representations across different sensors.
Moreover, \NAME-Pretrain spans a hierarchy of spatial scales, where observations ranging from sub-meter to hundred-meter resolution serve to characterize lunar surface morphology, topography, and geological context at distinct spatial granularities.
Together, these multiscale observations support representation learning across both fine-scale geomorphological structures and broad-scale topographic patterns.

\begin{figure*}[!t]
    \centering
    \includegraphics[width=0.92\textwidth]{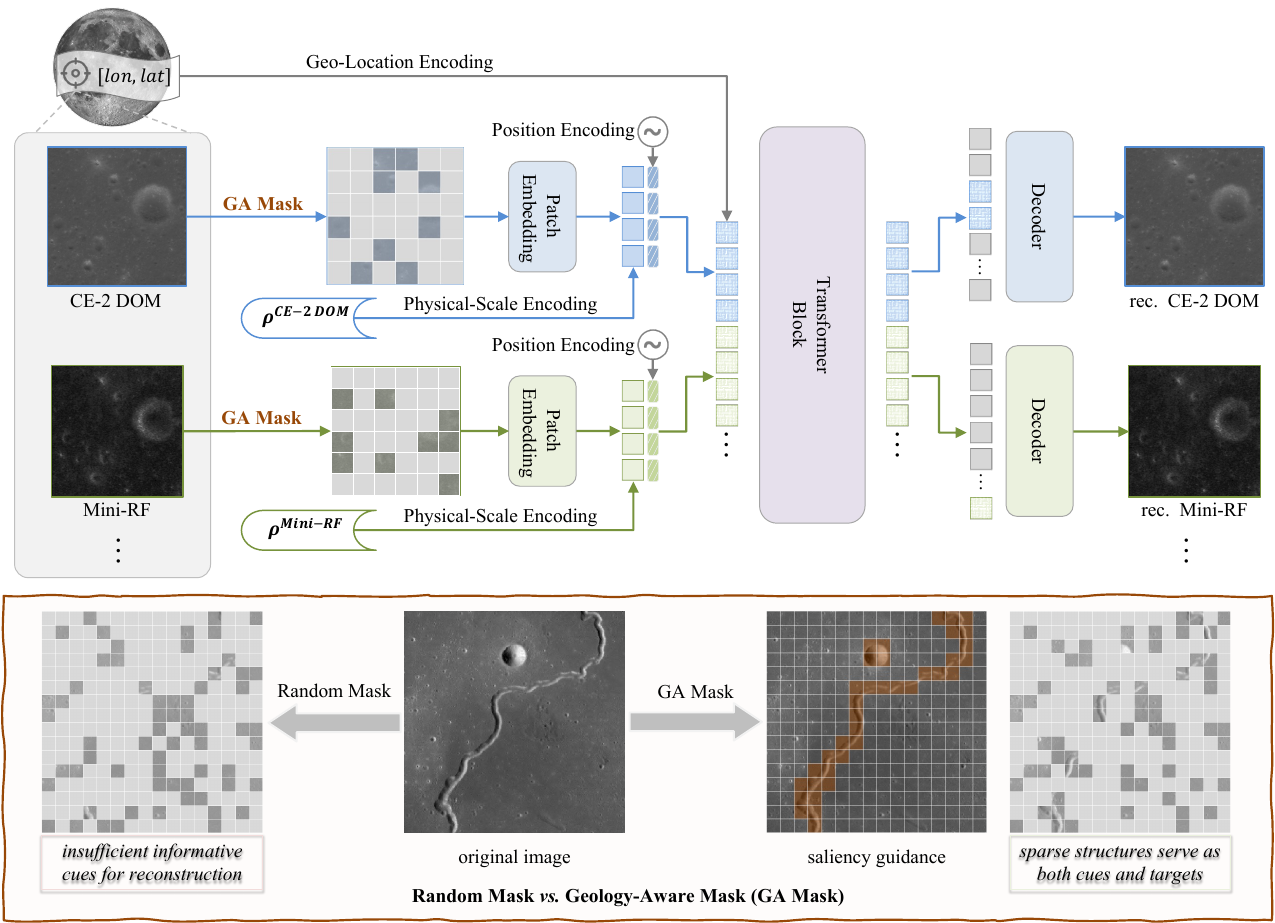}
    \caption{Overview of \NAME-FM for unified representation learning across heterogeneous lunar observations. Source-specific hierarchical embeddings and a shared Transformer support multi-source modeling, while physical-scale and geographic encodings provide observation-scale and regional context. Geology-aware masking uses structural saliency to guide patch selection, allowing sparse geomorphological structures to serve as both visible cues and reconstruction targets. Source-specific decoders provide masked reconstruction supervision.}
    \label{fig:lanyue_architecture}
\end{figure*}

\section{\NAME-FM}

Based on the constructed \NAME-Pretrain, we introduce \NAME-FM for unified representation learning across heterogeneous lunar observations. 
Fig.~\ref{fig:lanyue_architecture} illustrates the overall architecture of \NAME-FM, which takes a variable set of multi-source observations at native resolutions over the same geographic footprint, along with their corresponding metadata, as input, and performs self-supervised pretraining through a geology-aware masking strategy.

\subsection{Model Architecture}
Considering that lunar landforms exhibit substantial variation in their apparent sizes (\eg{}, 
the diameters of impact craters can range from a few to several hundred pixels within a single image), 
\NAME-FM adopts a multi-source extension of the HiViT architecture~\cite{zhanghivit}.
Its hierarchical design supports the extraction of features at multiple spatial scales, 
while its lightweight early stages can be specialized to accommodate heterogeneous inputs originating from different data sources.

Let the multi-source input to \NAME-FM be denoted by $\mathcal{X}_n=\{\mathbf{x}_n^{(s)}\}_{s\in\mathcal{S}_n}$,
where $\mathcal{S}_n$ denotes the subset of lunar remote sensing data sources with observations available for the $n$-th sample,
and $\mathbf{x}_n^{(s)}$ denotes the corresponding observation acquired from source $s$.
The constituent observations within each sample cover the same geographic footprint while retaining their respective native spatial resolutions.
Strict pixel-level co-registration between observations from different sources within a sample is not assumed.
Each observation $\mathbf{x}_n^{(s)}$ is partitioned into a set of $L_n^{(s)}$ non-overlapping patches of size $p_s\times p_s$ pixels, denoted by $\{\mathbf{P}_{n,i}^{(s)}\}_{i=1}^{L_n^{(s)}}$.
To reconcile the distinct characteristics of heterogeneous data sources with unified representation learning, patches from source $s$ are projected into a common $d$-dimensional token space through the first two source-specific stages of HiViT, yielding a visual token $\mathbf{v}_{n,i}^{(s)}$ for each patch. 
These two-stage branches follow the same architecture but are parameterized independently, with the output dimension of each branch fixed at $d=512$.

\noindent{\textbf{Physical-Scale Encoding}}.
Since spatial resolutions vary across different data sources, patches that appear visually similar may correspond to lunar structures at markedly different physical scales.
We therefore introduce a physical-scale encoding for each observation. 
The native spatial resolution of observation $\mathbf{x}_n^{(s)}$ is denoted by $\rho_n^{(s)}$, and the physical width covered by each patch is given by $\ell_n^{(s)}=p_s\rho_n^{(s)}$. 
These two quantities are jointly encoded in the logarithmic domain as
\begin{equation}
    \mathbf{a}_n^{(s)}
    =
    \left[
    \log\rho_n^{(s)},
    \log\ell_n^{(s)}
    \right]^{\top}.
\end{equation}
This logarithmic parameterization compresses the dynamic range of the scale metadata and consistently expresses proportional scale changes, facilitating the learning of physical-scale embeddings across widely varying spatial resolutions.
The resulting scale vector is then mapped to a $d$-dimensional physical-scale embedding $\mathbf{e}_{\mathrm{scale},n}^{(s)}$ through a two-layer MLP equipped with a GELU activation function. 
This embedding is shared by all patch tokens derived from the observation $\mathbf{x}_n^{(s)}$ and provides an explicit reference to their underlying physical spatial scale.

\noindent{\textbf{Geo-Location Encoding}}.
The morphology and geological properties of the lunar surface vary markedly across different regions. 
The nearside, for example, exhibits a distribution of landforms distinct from that observed on the farside.
Geographic coordinates can thus provide informative spatial context for representation learning of lunar terrain.
Accordingly, in addition to encoding the spatial scale of each observation, we incorporate the geographic location of each sample into its token representations to account for regional variations across the lunar surface.
We denote the geographic location of each sample by the longitude and latitude of its center, $\mathbf{g}_n=(\lambda_n,\phi_n)$.
To avoid the discontinuity arising at the longitude boundary ($\pm 180^\circ$), we convert the coordinates to radians and map them onto the three-dimensional unit sphere:
\begin{equation}
    \mathbf{c}_n =
    \left[
        \cos\phi_n\cos\lambda_n,\,
        \cos\phi_n\sin\lambda_n,\,
        \sin\phi_n
    \right]^{\top},
\end{equation}
where $\lambda_n$ and $\phi_n$ are expressed in radians.
We then apply a multi-frequency Fourier encoding to $\mathbf{c}_n$:
\begin{equation}
    \gamma(\mathbf{c}_n)
    =
    \underset{k=1,\ldots,N_f}{\operatorname{Concat}}
    \left[
        \sin\left(\frac{2\pi\mathbf{c}_n}{\tau_k}\right),
        \cos\left(\frac{2\pi\mathbf{c}_n}{\tau_k}\right)
    \right],
\end{equation}
where $N_f$ denotes the total number of frequency bands and $\tau_k$ is the wavelength of the $k$-th band, given by $\tau_k=\exp\bigl(\log\tau_{\min}+\frac{k-1}{N_f-1}(\log\tau_{\max}-\log\tau_{\min})\bigr)$, with $\tau_{\min}$ and $\tau_{\max}$ denoting the lower and upper wavelength bounds, respectively.
The resulting Fourier features are subsequently projected into the $d$-dimensional token space through a two-layer MLP, yielding the geographic embedding $\mathbf{e}_{\mathrm{geo},n}\in\mathbb{R}^{d}$.
Within each sample, the geographic embedding is shared across the available data sources and broadcast to all visual tokens derived from those sources.
Since valid geographic coordinates may be unavailable in practice, we introduce a learnable token serving as a placeholder for missing geographic metadata. 
Throughout the training process, we randomly drop geographic metadata with probability $p_{\mathrm{geo}}$ to simulate such cases.

Each visual token is then enriched with the corresponding positional, physical-scale, and geographic embeddings:
\begin{equation}
    \mathbf{z}_{n,i}^{(s)}
    =
    \mathbf{v}_{n,i}^{(s)}
    +\mathbf{p}_{n,i}^{(s)}
    +\mathbf{e}_{\mathrm{scale},n}^{(s)}
    +\mathbf{e}_{\mathrm{geo},n},
\end{equation}
where $\mathbf{p}_{n,i}^{(s)}$ denotes the positional embedding of the $i$-th patch from source $s$.
The visible tokens from all available sources within each sample are concatenated and fed into the shared main stage of HiViT for masked autoencoding, where within-source spatial dependencies and cross-source relationships are jointly modeled through self-attention, supporting the learning of general-purpose representations for diverse lunar interpretation tasks.

\subsection{Pre-training}
\noindent{\textbf{Geology-Aware Masking Strategy}}. 
To promote the learning of informative geomorphological features from lunar observations characterized by homogeneous textures and sparsely distributed geological cues, we introduce a geology-aware masking strategy for self-supervised pretraining.
It incorporates structural cues into the random selection of patches while maintaining a fixed masking ratio, thereby supporting the reconstruction of masked regions using informative context drawn from the visible patches.
For each observation $\mathbf{x}_n^{(s)}$, we first compute structural saliency scores $w_{n,i}^{(s)}\in[0,1]$ for its patches $\{\mathbf{P}_{n,i}^{(s)}\}_{i=1}^{L_n^{(s)}}$ based on the magnitude of their Sobel gradients, which highlight edges and morphological structures.
The resulting saliency scores are then used to guide the masking process during pretraining. 
Specifically, each patch is assigned a random value $U_{n,i}^{(s)}\sim\mathcal{U}(0,1)$. 
The selection score assigned to each patch is then defined as:
\begin{equation}
Q_{n,i}^{(s)} = U_{n,i}^{(s)} - \alpha B_{n,i}^{(s)}w_{n,i}^{(s)},
\end{equation}
where $B_{n,i}^{(s)}\sim\operatorname{Bernoulli}(\eta)$ is sampled independently for each patch to determine whether saliency guidance is applied, thereby reducing the tendency to retain all salient structures as visible cues and leave predominantly uninformative background regions as reconstruction targets.
The parameter $\eta$ specifies the probability with which saliency guidance is applied, while $\alpha$ controls the extent to which the saliency scores influence the selection of visible patches.

For a given masking ratio $r_s$, the $K_n^{(s)}=\lfloor(1-r_s)L_n^{(s)}\rfloor$ patches with the smallest selection scores are retained as visible inputs.
In this way, sparse geomorphological structures can contribute to the reconstruction process by serving as contextual cues in visible patches and as reconstruction targets in masked patches.
It helps alleviate the difficulty of inferring landform morphology when the available context is limited. Meanwhile, it helps address the limited supervision of critical geomorphological details and structural variations that can arise when reconstruction is restricted to homogeneous regions.

For NAC observations, however, the high spatial resolution resolves small-scale landforms and local textures in regions that appear homogeneous in observations acquired at coarser resolutions. 
We therefore adopt random masking rather than geology-aware masking in the NAC branch to support the learning of fine-scale morphological representations from these observations.

\noindent{\textbf{Reconstruction Target}}. 
A dedicated decoder is deployed for each of the data sources to provide supervision through masked reconstruction. The encoded tokens at visible positions are combined with learnable mask tokens that are placed at the masked positions to form a complete input sequence. 
After positional embeddings are added, the full sequence is processed by a stack of $D_{\mathrm{dec}}$ Transformer blocks to yield patch-level reconstructions. 

The pretraining of \NAME-FM proceeds in two stages.
In the first stage, the model is trained on approximately 3.11 million multimodal samples anchored to the geographic footprints of CE-2 DOM patches. 
Each sample integrates complementary observations that cover the same lunar region, while strict pixel-level co-registration across these observations is not required. 
The training objective is formulated as a weighted combination of reconstruction losses computed from all data sources available within each geographic footprint, where the reconstruction loss of each source is defined as the mean squared error over valid pixels inside masked patches.
In the second stage, LROC NAC samples are introduced to continue pretraining the model obtained in the first stage.
Reconstruction on NAC samples is coupled with distillation from the first-stage model, encouraging the learning of fine-scale geomorphological features while preserving previously learned multi-source representations.

\begin{table*}[!t]
\centering
\caption{Summary of the 12 datasets included in \NAME-Bench.}
\label{tab:lanyue_bench}
\setlength{\tabcolsep}{0.4pt}
\renewcommand{\arraystretch}{1.25}
\newcommand{\BenchDataFourSources}{\makebox[149pt][c]{CE-2 DOM/CE-2 DEM/LROC WAC/SLDEM}}
\begin{tabular*}{\linewidth}{@{\extracolsep{\fill}}lcc@{\hspace{2.3pt}}ccc@{}}
\toprule
Dataset & Data & \# Samples & Image Size & Task & Source \\
\midrule
\multicolumn{6}{l}{\textbf{\textit{Lunar Geomorphological Perception}}} \\
ODPLCD & LROC WAC/SLDEM & 2,784 & $593\times593$ & crater detection & ODPLCD~\cite{10299641} \\
MSLCD & \BenchDataFourSources & 8,881 & $512\times512$ & crater detection & new \\
Moon-Crater-Seg & SLDEM & 6,000 & $256\times256$ & crater segmentation & Moon Crater data\cite{anton_feldmann_2021_5563001} \\
ODPLCD-Seg & LROC WAC/SLDEM & 2,494 & $593\times593$ & crater segmentation & new \\
lunarRilles & LROC WAC/SLDEM & 2,325 & $512\times512$ & sinuous rille segmentation & Sinuous Rilles Dataset~\cite{rs16091602} \\
lunarBoulder & LROC NAC & 686 & $500\times500$ & boulder detection & Boulder Database~\cite{Prieur2023BoulderNet} \\
\midrule
\multicolumn{6}{l}{\textbf{\textit{Lunar Cross-Source Correspondence}}} \\
LunarOSR & CE-2 DOM/Mini-RF & 1,750 & $512\times512$ & cross-modal lunar image registration & new \\
LunarICR & \BenchDataFourSources & 1,200 & $512\times512$ & instance-level lunar crater retrieval & new \\
\midrule
\multicolumn{6}{l}{\textbf{\textit{Lunar Geoscientific Characterization}}} \\
LunarSAC & LROC WAC/SLDEM & 14,634 & $512\times512$ & surface age classification & new \\
LROCNet & LROC NAC & 5,000 & $227\times227$ & crater classification & LROCNet~\cite{LROCNet} \\
LunarSCC & Mini-RF & 600 & $224\times224$ & crater classification & new \\
LunarPSRC & CE-2 DOM/LROC WAC & 406 & $224\times224$ & PSR identification & new \\
\bottomrule
\end{tabular*}
\end{table*}

\begin{figure*}[!t]
    \centering
    \includegraphics[width=\textwidth]{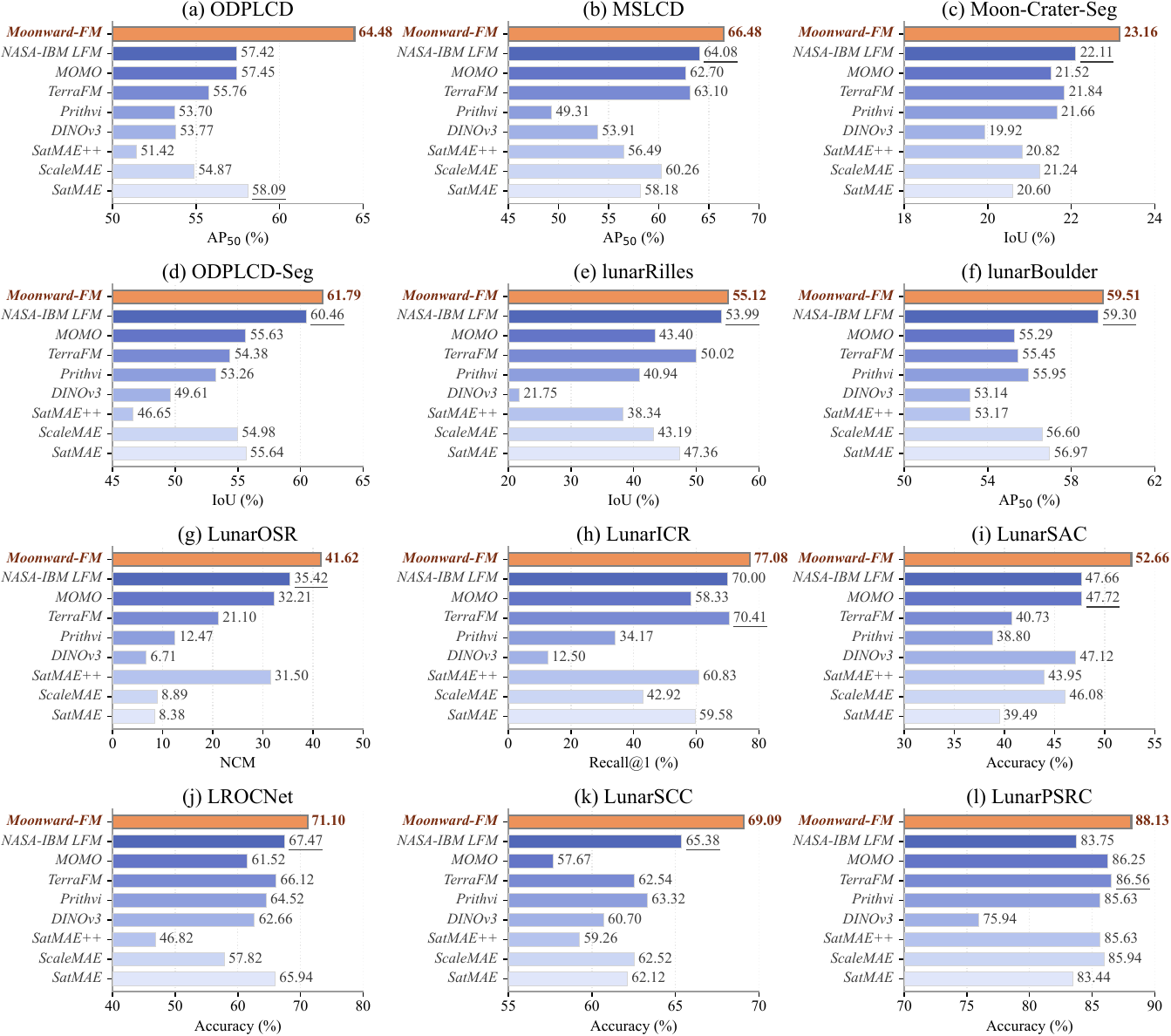}
    \caption{Performance comparison of \NAME-FM with representative foundation models across the 12 datasets in \NAME-Bench. The best and second-best results are highlighted in bold and underlined, respectively.}
    \label{fig:lanyue_bench_results}
\end{figure*}

\section{\NAME-Bench}
We establish \NAME-Bench, a comprehensive benchmark designed for evaluating the transferability of lunar foundation models across a diverse set of downstream tasks.
The benchmark comprises 12 datasets in total, including five derived from publicly available datasets and seven newly constructed in this work, as summarized in Table~\ref{tab:lanyue_bench}.
These datasets are organized into three categories: lunar geomorphological perception, lunar cross-source correspondence, and lunar geoscientific characterization. 
Collectively, they cover observations at multiple spatial resolutions and across different sensing modalities, landforms spanning a wide range of scales, as well as a variety of task formulations and geological targets.

\textbf{Lunar geomorphological perception} focuses on localizing and delineating lunar landforms across diverse scales and morphologies.
It draws on four publicly available datasets, including ODPLCD~\cite{10299641} for crater detection, Moon-Crater-Data~\cite{anton_feldmann_2021_5563001} for crater segmentation, Sinuous-Rilles-Dataset~\cite{rs16091602} for sinuous rille segmentation, and Boulder Database~\cite{Prieur2023BoulderNet} for boulder detection.
Of these datasets, Moon-Crater-Data and Boulder Database are incorporated as curated subsets of the original collections.
Specifically, we exclude samples of poor quality from Moon-Crater-Data and select 6,000 images through stratified sampling based on crater annotation density, yielding Moon-Crater-Seg.
And for Boulder Database, we retain only the lunar subset and divide its images into patches of $500\times500$ pixels, yielding lunarBoulder. 

In addition, we introduce MSLCD for crater detection across a wider range of sizes than ODPLCD, and ODPLCD-Seg for crater segmentation from paired optical and elevation observations.
Specifically, MSLCD incorporates higher-resolution CE-2 DOM and CE-2 DEM data alongside LROC WAC and SLDEM observations, which supports the detection of smaller impact craters.
Its annotations are manually created and refined with reference to the Robbins catalog~\cite{Robbins2019} and the Tycho catalog~\cite{la_grassa_2025_14715016}.
ODPLCD-Seg extends ODPLCD with segmentation masks generated from crater geometric parameters in the Robbins catalog~\cite{Robbins2019}.
It complements Moon-Crater-Data, which relies solely on elevation data, by incorporating optical information into the crater segmentation task.

\textbf{Lunar cross-source correspondence} focuses on establishing correspondences between lunar observations acquired from different data sources, supporting multimodal data integration and lunar localization.
We construct LunarOSR for optical-SAR image registration and LunarICR for instance-level crater retrieval.
Specifically, LunarOSR comprises paired CE-2 DOM and Mini-RF SAR images, each manually annotated with 7-11 pairs of corresponding points.
LunarICR involves identifying the same impact crater across two types of paired observations, namely CE-2 DOM paired with CE-2 DEM and LROC WAC paired with SLDEM. It is constructed based on the Robbins catalog~\cite{Robbins2019} and includes craters with diameters ranging from $1$ to $100$ $km$, supporting the evaluation of cross-source crater recognition for lunar localization.

\textbf{Lunar geoscientific characterization} focuses on the prediction of geoscientific attributes associated with lunar terrain and landforms.
It includes the publicly available LROCNet dataset~\cite{LROCNet}, which provides LROC NAC image patches labeled as fresh crater with impact ejecta, old crater, or none.
We further construct LunarSAC for lunar surface age classification, LunarSCC for SAR-based crater classification, and LunarPSRC for permanently shadowed region (PSR) identification, extending the evaluation to a broader range of geoscientific attributes and observational settings.
Specifically, LunarSAC comprises paired LROC WAC and SLDEM observations, with each pair assigned a surface age label selected from Copernican, Eratosthenian, Imbrian, Nectarian, or Pre-Nectarian, based on the geologic map released by USGS Astrogeology Science Center~\cite{fortezzo2020release}.
LunarSCC comprises Mini-RF SAR images, whose radar scattering characteristics reflect rock abundance and surface roughness that evolve as craters degrade, with crater locations and age labels derived from the corrected FT2014 catalog~\cite{fassett2018temporal}.
LunarPSRC uses paired CE-2 DOM and LROC WAC observations acquired at different times to identify permanently shadowed regions, with the corresponding labels derived from the database of water-ice-bearing PSRs compiled by Lemelin et al.~\cite{lemelin2021framework}.

\begin{figure*}[!t]
    \centering
    \includegraphics[width=\textwidth]{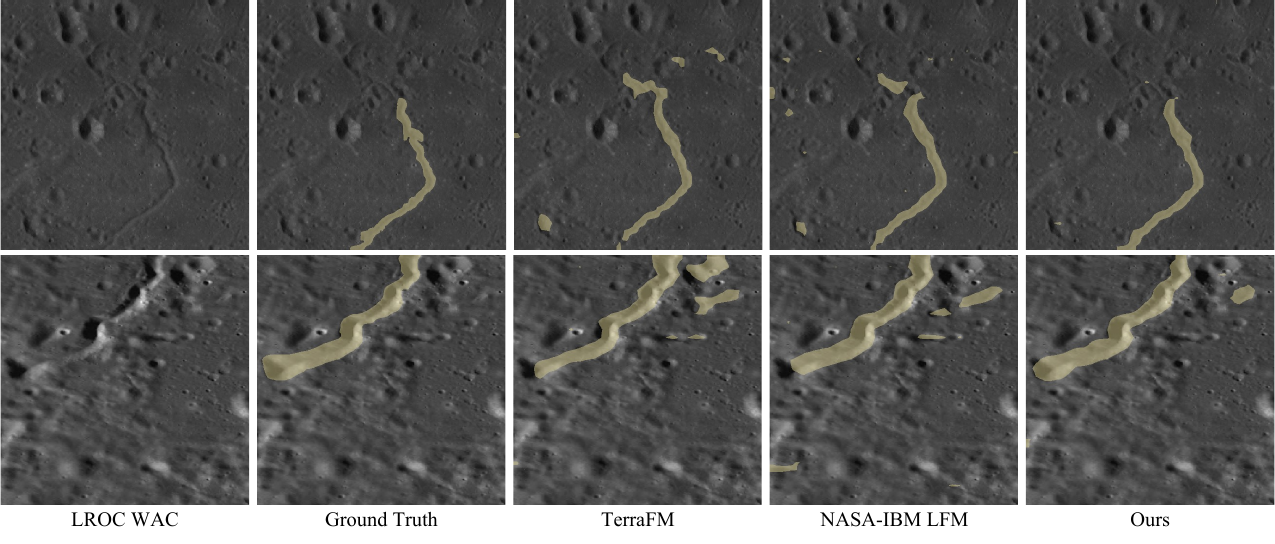}
    \caption{Qualitative comparison of sinuous rille segmentation results from \NAME-FM and the best-performing baselines, \ie{}, NASA--IBM LFM and TerraFM, on the lunarRilles dataset.}
    \label{fig:lanyue_vis_results_rilles}
\end{figure*}

\section{Experiments}
\subsection{Pre-training Implementation}
\NAME-FM is pretrained on \NAME-Pretrain for 12 epochs using eight NVIDIA A800 80GB GPUs, with a batch size of 24 per GPU. Training takes approximately 3 days.
The patch size $p_s$ is set to $16$ for $s\in\{\text{CE-2 DOM}, \text{CE-2 DEM}, \text{Mini-RF}, \text{LROC NAC}\}$ and to $8$ for $s\in\{\text{LROC WAC}, \text{SLDEM}\}$.
Each reconstruction decoder comprises $D_{\mathrm{dec}}=4$ Transformer blocks.
The masking ratio $r_s$ is set to $75\%$, with the saliency guidance activated with a probability of $\eta=0.5$ and its influence on patch selection controlled by $\alpha=0.7$.
The number of frequency bands $N_f$ for geo-location encoding is set to 32, with wavelength bounds $\tau_{\min}$ and $\tau_{\max}$ set to $10^{-4}$ and $2.0$, respectively.
The probability of randomly dropping geographic metadata during pretraining is set to $p_{\mathrm{geo}}=0.7$.

\subsection{Benchmark Results}
\subsubsection{Experiments on \NAME-Bench}
We compare \NAME-FM with 8 representative foundation models across the 12 datasets in \NAME-Bench, including both unimodal and multimodal models, with applications spanning lunar observation (NASA-IBM LFM~\cite{fraccaro2026multimodal}), Mars observation (MOMO~\cite{purohit2026momo}) and Earth observation (TerraFM~\cite{danish2026terrafm}, Prithvi~\cite{11296896}, DINOv3~\cite{simeoni2025dinov3}, SatMAE++~\cite{noman2024rethinking}, ScaleMAE~\cite{reed2023scale} and SatMAE~\cite{NEURIPS2022_01c561df}).
To ensure a fair comparison, we use consistent downstream adaptation settings across models within each task. The results are presented in Fig.~\ref{fig:lanyue_bench_results}.

\noindent\textbf{Performance on Lunar Geomorphological Perception}.
For the crater detection tasks, we equip the frozen pretrained encoder with SimpleFPN to construct multiscale features and a Faster R-CNN head to predict crater bounding boxes.
We observe that the relative strengths of existing foundation models vary across datasets.
SatMAE achieves the best performance among the baselines on ODPLCD.
By comparison, MSLCD incorporates more data sources and covers a wider range of crater scales. 
On this dataset, the multimodal foundation models NASA-IBM LFM, MOMO and TerraFM surpass unimodal baselines.
Among the unimodal models, ScaleMAE performs best, as its inherent multi-scale reconstruction mechanism effectively balances fine local details and global structural information, making it better adaptable to the wide scale distribution of craters in MSLCD. 
\NAME-FM surpasses the strongest baselines on ODPLCD and MSLCD by $6.39$ and $2.40$ points in AP$_{50}$, respectively, highlighting the effectiveness of its pretrained representations for crater detection across heterogeneous observations and spatial scales.

For the segmentation tasks, we combine the frozen encoder with a lightweight convolutional segmentation head to produce pixel-level predictions.
\NAME-FM achieves superior performance on both crater segmentation and sinuous rille segmentation tasks.
We conduct a qualitative comparison on the lunarRilles dataset, as shown in Fig.~\ref{fig:lanyue_vis_results_rilles}. Compared with the best-performing baselines, \ie{}, NASA--IBM LFM and TerraFM, \NAME-FM produces more continuous rille delineations with fewer spurious predictions, suggesting that its learned representations better capture the morphology and spatial continuity of geological structures.

For the boulder detection task, considering the tiny scale of lunar boulders, we equip an additional shallow CNN branch to extract fine-grained high-resolution details directly from input NAC images, which are fused with deep semantic features derived from the frozen encoder before being fed into Mask R-CNN to predict bounding boxes.
The lunar foundation models, \NAME-FM and NASA--IBM LFM, outperform foundation models developed for Earth and Mars observations.
Besides, \NAME-FM and NASA--IBM LFM achieve comparable performance, as both adopt the same random masking strategy for NAC pretraining.

Overall, \NAME-FM achieves the best performance on all six geomorphological perception datasets, highlighting the effectiveness and transferability of its pretrained representations across diverse landform scales, morphologies, and prediction granularities.

\begin{figure*}[!t]
    \centering
    \includegraphics[width=\textwidth]{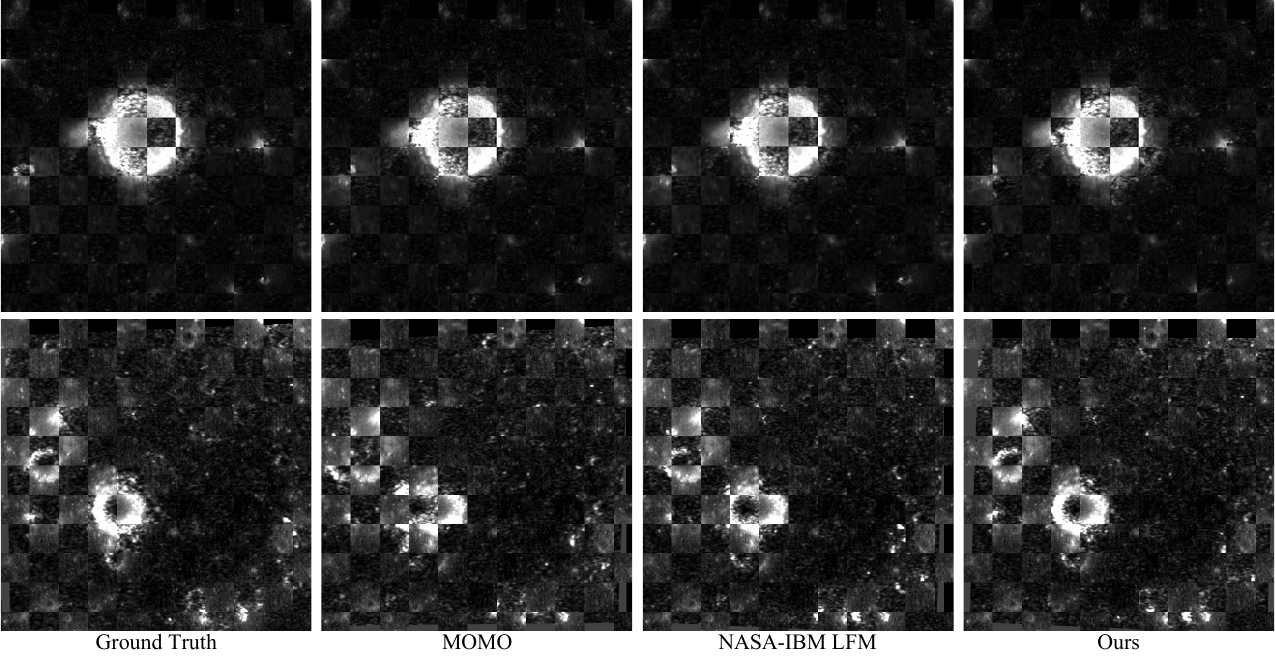}
    \caption{Qualitative comparison of cross-modal lunar image registration results from \NAME-FM and the best-performing baselines, \ie{}, NASA--IBM LFM and MOMO, on the lunarOSR dataset.}
    \label{fig:lanyue_vis_results_OSR}
\end{figure*}

\noindent\textbf{Performance on Lunar Cross-Source Correspondence}.
For the image registration task, we attach a matching head adapted from FHReg~\cite{yan2026ultra} to the frozen pretrained encoder. Bidirectional coarse matching followed by local refinement is adopted to establish correspondences between optical and SAR images.
For the instance-level crater retrieval task, we globally pool and concatenate source-specific features from the pretrained encoder, then apply linear projection and normalization to obtain image descriptors. Candidate images are ranked by cosine similarity to retrieve the same crater across data sources.
\NAME-FM achieves state-of-the-art performance on both datasets, outperforming the strongest baselines by 6.20 in NCM (Number of Correct Matches) on LunarOSR and by 6.67 points in Recall@1 on LunarICR. It suggests that its pretrained representations accommodate differences in heterogeneous lunar observations while preserving distinctive landform information for cross-source association.
Fig.~\ref{fig:lanyue_vis_results_OSR} presents qualitative registration results on LunarOSR. The optical and SAR images are aligned via affine transformations estimated from matched point pairs and then rendered as checkerboard overlays. We can observe that the registration results from \NAME-FM show greater continuity of crater rims across adjacent tiles.

\noindent\textbf{Performance on Lunar Geoscientific Characterization}.
We apply global average pooling to features extracted by the frozen pretrained encoder, followed by a linear classification head to predict task-specific labels.
We observe that \NAME-FM achieves the highest accuracy across datasets targeting different lunar geoscientific attributes. It demonstrates that the pretrained representations extend their utility from locating and matching landforms to distinguishing their scientific properties.
For crater classification, \NAME-FM outperforms the strongest baselines by 3.63 points on LROCNet and 3.71 points on LunarSCC. The consistent performance gains across optical and SAR observations further validate its applicability under diverse observation scenarios.

\begin{table*}[!t]
\centering
\caption{Performance of \NAME-FM on the four datasets in SomBench, the accompanying
benchmark of NASA--IBM LFM. mAP is reported for Robbins Craters and NAC Hand Labeled, IoU for Irregular Mare Patches, and RMSE for Lunar Ice Prospectivity.  Baseline results are taken directly from Fraccaro et al.~\cite{fraccaro2026multimodal}.}
\label{tab:SomBench}
\renewcommand{\arraystretch}{1.15}
\begin{tabular}{>{\raggedright\arraybackslash}m{\dimexpr0.26\textwidth-2\tabcolsep\relax}*{4}{>{\centering\arraybackslash}m{\dimexpr0.185\textwidth-2\tabcolsep\relax}}}
\toprule
& Robbins Craters & NAC Hand Labeled & Irregular Mare Patches & Lunar Ice Prospectivity \\
\midrule
ResNet-50 (ImageNet) & 0.2148 \textpm{} 0.0018 & 0.1411 \textpm{} 0.0036 & 0.4731 \textpm{} 0.0114 & 0.0788 \textpm{} 0.0004 \\
ResNet-50 (random) & 0.2077 \textpm{} 0.0016 & 0.1296 \textpm{} 0.0034 & 0.3496 \textpm{} 0.0323 & 0.0695 \textpm{} 0.0007 \\
ViT-B MAE (ImageNet) & 0.2259 \textpm{} 0.0054 & 0.1236 \textpm{} 0.0119 & 0.5541 \textpm{} 0.0369 & 0.0917 \textpm{} 0.0009 \\
ConvNeXt-B (IN22k) & 0.2308 \textpm{} 0.0067 & 0.1464 \textpm{} 0.0060 & 0.5374 \textpm{} 0.0197 & 0.0442 \textpm{} 0.0008 \\
ConvNeXtV2-B (IN22k) & 0.2396 \textpm{} 0.0037 & 0.1345 \textpm{} 0.0085 & 0.5687 \textpm{} 0.0181 & 0.0439 \textpm{} 0.0008 \\
SwinV2-B (ImageNet) & 0.2420 \textpm{} 0.0047 & 0.1552 \textpm{} 0.0086 & 0.5555 \textpm{} 0.0159 & 0.0377 \textpm{} 0.0004 \\
DaViT-B (ImageNet) & 0.2347 \textpm{} 0.0029 & 0.1501 \textpm{} 0.0096 & 0.5623 \textpm{} 0.0055 & 0.0469 \textpm{} 0.0007 \\
\midrule
NASA-IBM LFM (frozen) & 0.1871 \textpm{} 0.0024 & 0.1295 \textpm{} 0.0038 & 0.5709 \textpm{} 0.0114 & 0.0357 \textpm{} 0.0007\\
NASA-IBM LFM (LoRA) & 0.2581 \textpm{} 0.0017 & 0.1543 \textpm{} 0.0098 & 0.5593 \textpm{} 0.0137 & \textbf{0.0330 \textpm{} 0.0005}\\
\rowcolor{yellow!15}
\NAME-FM (frozen) & 0.2290 \textpm{} 0.0027 & 0.1392 \textpm{} 0.0018 & 0.5735 \textpm{} 0.0107 & 0.0611 \textpm{} 0.0012\\
\rowcolor{yellow!15}
\NAME-FM (LoRA) & \textbf{0.2835 \textpm{} 0.0034} & \textbf{0.1924 \textpm{} 0.0035} & \textbf{0.5818 \textpm{} 0.0124} & 0.0389 \textpm{} 0.0002 \\
\bottomrule
\end{tabular}
\end{table*}

\begin{figure*}[!t]
    \centering
    \includegraphics[width=0.16\textwidth]{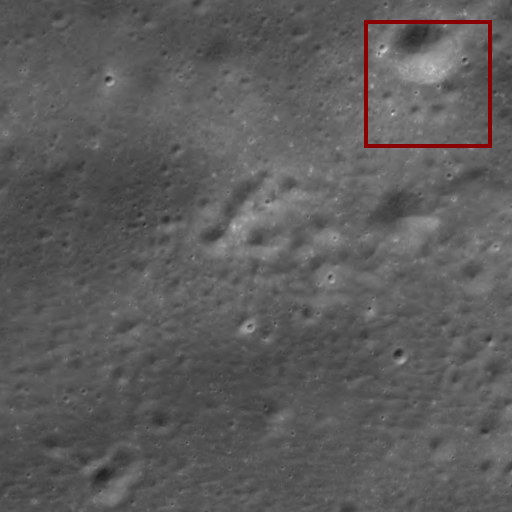}\hspace{0.2pt}
    \includegraphics[width=0.16\textwidth]{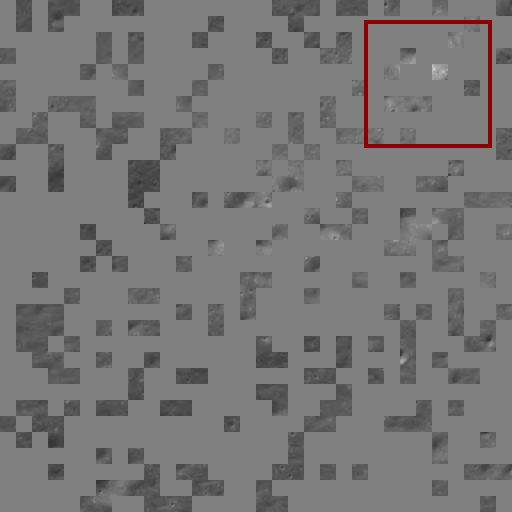}\hspace{0.2pt}
    \includegraphics[width=0.16\textwidth]{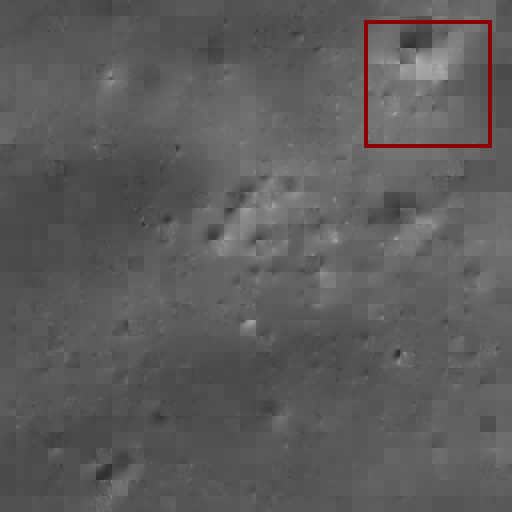}\hspace{0.2pt}
    \includegraphics[width=0.16\textwidth]{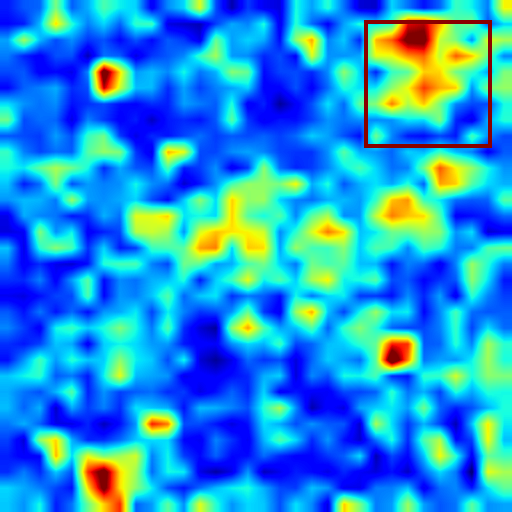}\hspace{0.2pt}
    \includegraphics[width=0.16\textwidth]{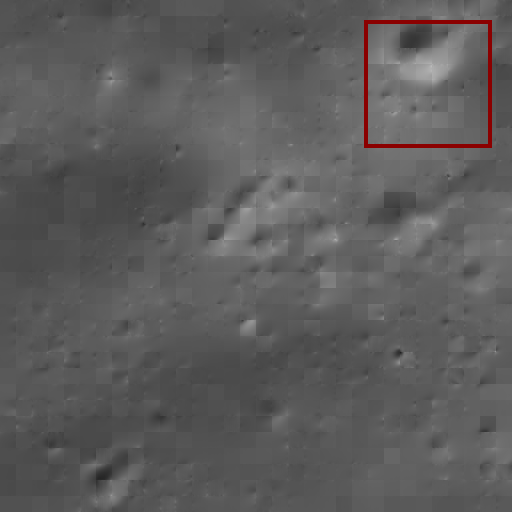}\hspace{0.2pt}
    \includegraphics[width=0.16\textwidth]{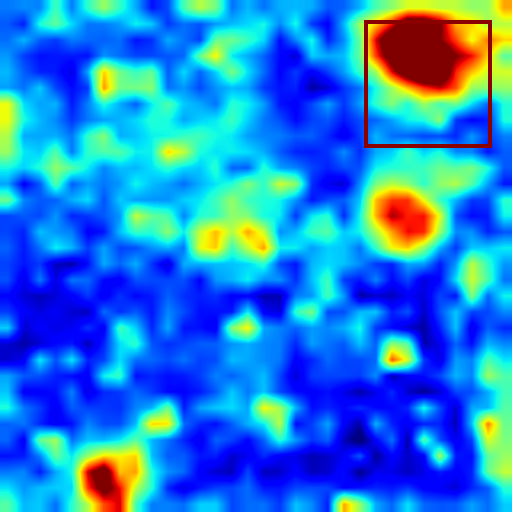}\\\vspace{-6pt}
    \captionsetup[subfloat]{font={scriptsize,rm}}
    \subfloat[]{\includegraphics[width=0.16\textwidth]{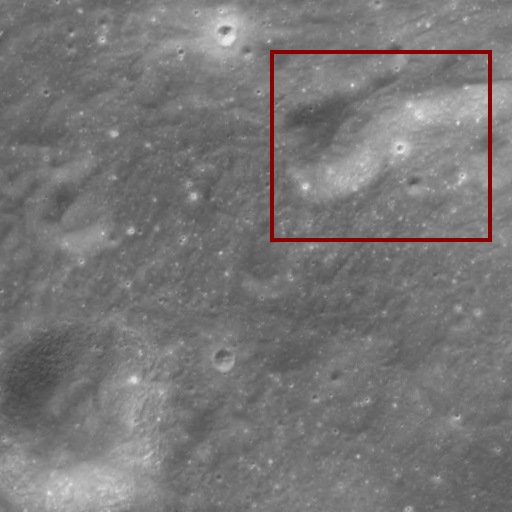}}\hspace{0.2pt}
    \subfloat[]{\includegraphics[width=0.16\textwidth]{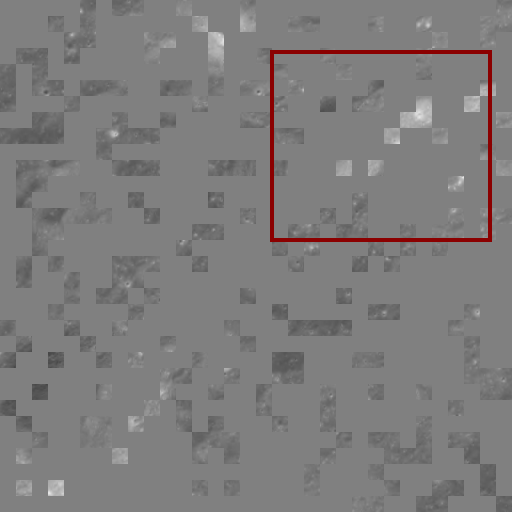}}\hspace{0.2pt}
    \subfloat[]{\includegraphics[width=0.16\textwidth]{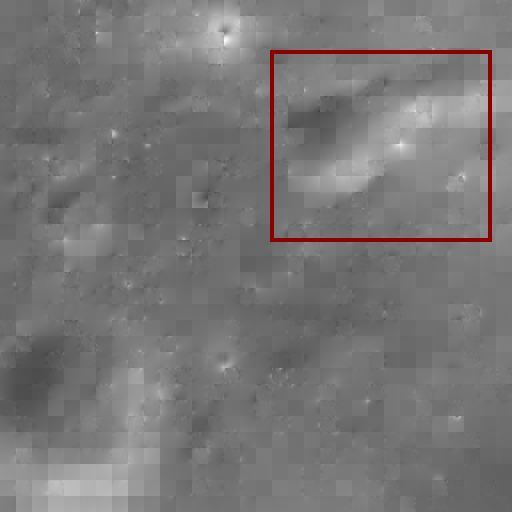}}\hspace{0.2pt}
    \subfloat[]{\includegraphics[width=0.16\textwidth]{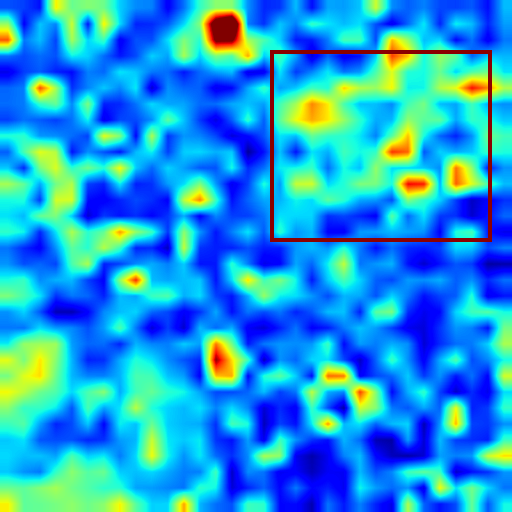}}\hspace{0.2pt}
    \subfloat[]{\includegraphics[width=0.16\textwidth]{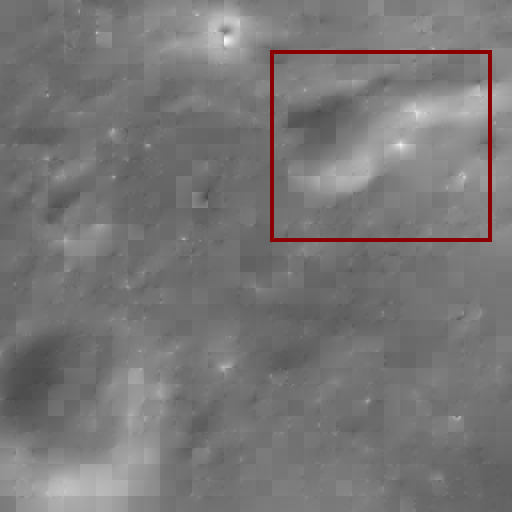}}\hspace{0.2pt}
    \subfloat[]{\includegraphics[width=0.16\textwidth]{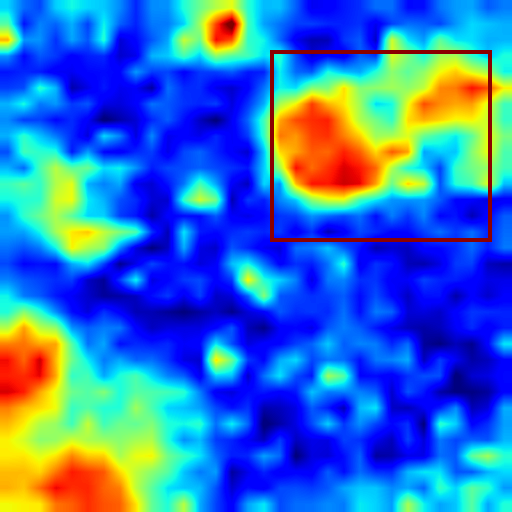}}
    \caption{Reconstruction results and feature heatmaps of foundation models under different pretraining masking strategies. (a) Original images. (b) Inputs masked with the geology-aware masking strategy. (c) Reconstructions of (b) from the model pretrained via random masking. (d) Feature heatmaps of (a) from the model pretrained via random masking. (e) Reconstructions of (b) from the model pretrained via geology-aware masking. (f) Feature heatmaps of (a) from the model pretrained via geology-aware masking. }
    \label{fig:ablation_comparison_rec}
\end{figure*}

\subsubsection{Experiments on SomBench}
We further validate the effectiveness of \NAME-FM on SomBench~\cite{fraccaro2026multimodal}, the accompanying benchmark of NASA--IBM LFM.
SomBench comprises four downstream datasets.
Robbins Craters and NAC Hand Labeled are crater detection datasets based on LROC WAC and LROC NAC imagery, respectively. 
Irregular Mare Patches provides LROC NAC imagery for segmentation, 
while Lunar Ice Prospectivity supports the regression of ice prospectivity from thermophysical, illumination, and terrain data.
For each dataset, we adopt two downstream adaptation settings reported for NASA--IBM LFM, with the pretrained encoders either frozen or fine-tuned using LoRA. 
The results are reported in Tab.~\ref{tab:SomBench}.
We observe that \NAME-FM outperforms NASA--IBM LFM on the three geomorphological perception datasets in SomBench under both downstream adaptation settings. 
Specifically, \NAME-FM achieves consistently better results when fine-tuned with LoRA than when the pretrained encoder is kept frozen. 
It surpasses all baselines that are fully fine-tuned on these datasets when adapted with LoRA, 
while remaining competitive with or outperforming these baselines when the pretrained encoder is kept frozen,
demonstrating the transferability of its pretrained representations to lunar landform detection and segmentation tasks.
Meanwhile, NASA--IBM LFM achieves the best performance on Lunar Ice Prospectivity. 
Unlike landform detection and segmentation, ice prospectivity regression requires learning the relationships between ice prospectivity and terrain characteristics, thermophysical properties, and permanent shadow conditions.
NASA--IBM LFM incorporates relevant physical metadata during pretraining, which may yield representations better suited to the task. In contrast, \NAME-FM pretraining does not explicitly incorporate such information, and its frozen representations show limited transferability to ice prospectivity regression. LoRA fine-tuning reduces the RMSE of \NAME-FM from 0.0611 to 0.0389, bringing its performance close to that of SwinV2-B, the strongest baseline under full fine-tuning. 

\subsection{Ablation Studies}
\indent\textbf{Effectiveness of the geology-aware masking strategy}. 
In this paper, we propose a geology-aware masking strategy in which sparse geological structures serve as both masking cues and reconstruction targets, thereby promoting the learning of representations that more effectively characterize lunar landforms.
To assess its effectiveness, we conduct an ablation study comparing the proposed strategy with standard random masking. 
Fig.~\ref{fig:ablation_comparison_rec}~(c) and (e) visualize reconstruction results from pretrained models adopting the two masking strategies under identical masked inputs. We observe that the model pretrained with the proposed strategy recovers clearer local structures and sharper contours that more closely match the original landform morphology.
We further visualize feature heatmaps obtained from the encoders of both pretrained models using the same unmasked image as input, as shown in Fig.~\ref{fig:ablation_comparison_rec}~(d) and (f), and we can find that the model pretrained with the proposed strategy exhibits more concentrated and spatially coherent responses around the highlighted geological structures.

Tab.~\ref{tab:masking_ablation} summarizes the performance of the two pretrained models on downstream tasks. 
The proposed strategy outperforms standard random masking across all evaluated benchmark datasets, supporting its effectiveness in learning representations that better characterize lunar landforms.
For instance, discriminative features are essential for establishing reliable keypoint correspondences in optical--SAR image registration. 
The model pretrained with the proposed geology-aware masking strategy can better capture geomorphological structures and their contextual relationships, helping reduce matching ambiguities arising from repetitive local textures. Correspondingly, it achieves a higher number of correct matches.

\begin{table*}[!t]
\centering
\caption{Comparison of random masking and geology-aware (GA) masking on six benchmark datasets.}
\label{tab:masking_ablation}
\setlength{\tabcolsep}{1pt}
\renewcommand{\arraystretch}{1.15}
\begin{tabular}{>{\raggedright\arraybackslash}p{0.13\textwidth}*{6}{>{\centering\arraybackslash}p{0.075\textwidth}}*{4}{>{\centering\arraybackslash}p{0.085\textwidth}}}
\toprule
 & \multicolumn{2}{c}{ODPLCD} & \multicolumn{2}{c}{lunarRilles} & \multicolumn{2}{c}{LunarOSR} & \multicolumn{2}{c}{LunarICR} & LunarSAC & LROCNet \\
\cmidrule(lr){2-3}\cmidrule(lr){4-5}\cmidrule(lr){6-7}\cmidrule(lr){8-9}\cmidrule(lr){10-10}\cmidrule(lr){11-11}
 & AP$_{50}$ & F1 & FIoU & F1 & RMSE & NCM & Recall@1 & Recall@5 & Accuracy & Accuracy \\
\midrule
Random Mask & 63.87 & 66.02 & 49.91 & 65.96 & 3.58 & 33.44 & 75.83 & 94.58 & 47.81 & 68.89 \\
GA Mask & \textbf{64.48} & \textbf{66.49} & \textbf{55.12} & \textbf{71.07} & \textbf{3.52} & \textbf{41.62} & \textbf{77.08} & \textbf{95.42} & \textbf{52.26} & \textbf{71.10} \\
\bottomrule
\end{tabular}
\end{table*}

\begin{table}[!t]
\centering
\caption{Ablation study of geo-location embeddings and physical-scale embeddings on MSLCD and LunarICR.}
\label{tab:masking_ablation_mslcd_icr}
\setlength{\tabcolsep}{4.2pt}
\renewcommand{\arraystretch}{1.15}
\begin{tabular}{l*{4}{>{\centering\arraybackslash}p{0.16\columnwidth}}}
\toprule
 & \multicolumn{2}{c}{MSLCD} & \multicolumn{2}{c}{LunarICR} \\
\cmidrule(lr){2-3}\cmidrule(lr){4-5}
 & AP$_{50}$ & F1 & Recall@1 & Recall@5 \\
\midrule
Vanilla & 65.12 & 46.93 & 66.25 & 91.25 \\
+Geo. Emb. & 65.24 & 51.24 & 72.08 & 92.08 \\
+Scale. Emb. & 66.32 & 49.79 & 73.67 & 93.75 \\
+Both (Ours) & \textbf{66.48} & \textbf{53.37} & \textbf{77.08} & \textbf{95.42} \\
\bottomrule
\end{tabular}
\end{table}

\indent\textbf{Effectiveness of metadata embeddings}.
In this paper, we introduce geo-location embeddings derived from longitude and latitude to help the model interpret lunar surface features within their regional context. Physical-scale embeddings are further incorporated to relate visual features to their physical scales across observations with different spatial resolutions. To assess their effectiveness, we conduct an ablation study on MSLCD and LunarICR, as summarized in Tab.~\ref{tab:masking_ablation_mslcd_icr}.
Notably, geo-location embeddings are replaced with an unknown-location vector during the evaluation on LunarICR. The gains from geo-location embeddings therefore reflect their contribution to representation learning during pretraining, rather than direct coordinate-based instance matching at test time.
Both embeddings yield improvements on MSLCD and LunarICR, while their combination achieves the best results across all reported metrics.
The gains are particularly pronounced for instance-level crater retrieval, which requires distinguishing individual craters despite cross-source variations in appearance and spatial sampling. The same crater may appear at different pixel scales and levels of detail across data sources, and physical-scale embeddings provide an explicit scale reference that reduces ambiguities arising from differing spatial resolutions and facilitates instance association across data sources.

\section{Conclusion}
In this paper, we present \NAME-FM, a lunar foundation model for unified representation learning across heterogeneous lunar observations. \NAME-FM is pretrained on \NAME-Pretrain, which contains approximately 3.29 million samples from six data sources, spanning optical imagery, topographic elevation, and radar backscatter at submeter to hundred-meter resolutions. To address the extensive visual homogeneity of lunar terrain, we introduce geology-aware masking that incorporates structural saliency into patch selection. By allowing sparse geological structures to serve as both contextual cues and reconstruction targets, this strategy promotes the learning of representations that better characterize lunar landforms.
We further establish \NAME-Bench, comprising 12 datasets across lunar geomorphological perception, lunar cross-source correspondence, and lunar geoscientific characterization. Comparisons with representative terrestrial and planetary foundation models show that \NAME-FM achieves the best overall performance, supporting its transferability across diverse sensors, spatial scales, and prediction granularities. Together, \NAME, \NAME-Pretrain, and \NAME-Bench provide a unified framework for developing and evaluating transferable representations for lunar remote sensing.

The current study is limited to optical imagery, elevation data, and SAR observations. Future work will explore efficient integration of additional observations, including imaging spectroscopy and thermal infrared data, to extend \NAME-FM to lunar mineralogical mapping, thermophysical characterization, and related applications.

\bibliographystyle{IEEEtran}
\bibliography{ref}

\vfill

\end{document}